\documentclass{article}
\usepackage[preprint,nonatbib]{neurips_2026}
\usepackage[T1]{fontenc}
\usepackage[utf8]{inputenc}
\usepackage{amsmath,amssymb,booktabs,tabularx,array}
\usepackage{graphicx,float}
\usepackage{pgfplots}
\usepgfplotslibrary{groupplots}
\usetikzlibrary{arrows.meta,positioning,calc}
\pgfplotsset{compat=1.18}
\graphicspath{{figures/}}
\usepackage[hidelinks]{hyperref}
\usepackage{algorithm}
\usepackage[noend]{algpseudocode}
\makeatletter
\renewcommand{\@noticestring}{Preprint.}
\makeatother
\newcolumntype{Y}{>{\raggedright\arraybackslash}X}
\title{Brawl Lab: From Imitation to Reinforcement Learning}
\author{%
  Sagar Chethan Kumar\\
  Department of Computer Science\\
  Columbia University
  \And
  Rohith Kanathur\\
  Department of Computer Science\\
  Columbia University
}
\hypersetup{pdftitle={Brawl Lab: From Imitation to Reinforcement Learning},pdfauthor={Sagar Chethan Kumar, Rohith Kanathur}}
\begin{document}
\maketitle

\begin{abstract}
How far can a fighting-game agent get by imitating an expert? What does it gain by learning from its own games? We trained a neural network to copy Chosen, the strongest built-in bot in the platform fighting game Brawlhalla. After four hours of training on 32,417 games, it predicted Chosen's button presses correctly 91\% of the time on unseen games, but only 48\% when Chosen changed buttons. It won just 2 of 300 games against the three hardest bots. We then let the same network learn from 4,096 games with Proximal Policy Optimization (PPO). Against the three hardest bots it won 290 of 300 games, including 96 of 100 against Chosen. In those same games, the share of active time it spent in states Chosen rarely visited fell from 13.0\% to 6.5\%. To our knowledge, this is the first learned Brawlhalla agent to reliably beat Chosen. We continued training against earlier versions of the policy for 1,024 games of self-play. The final policy won 72 of 100 games against its own version from halfway through self-play, but showed no clear gain against the built-in bots. Imitation was enough to beat the easier bots, but high accuracy on the expert's games was a poor guide to how well the agent would play on its own.
\end{abstract}

\section{Introduction}
Copying an expert is a simple way to train an agent: record what the expert does and learn to predict it. But the agent's own mistakes can take it to situations the expert rarely showed, where it has little to copy~\cite{dagger}. This matters beyond games, since imitation has also been used to teach cars to drive~\cite{nvidia}, drones to fly through forests~\cite{drone} and robot arms to do tasks such as opening a cup~\cite{aloha}. We want to know when copying is enough and when an agent needs to learn from its own experience. A fighting game is a good place to test this because one bad move can cost a life within seconds, and wins, lives and damage are easy to measure.

Brawlhalla is a platform fighting game. Two fighters share an open stage with edges they can fall off of. Each fighter starts with three lives, or \emph{stocks}. Hits add damage, making the next hit send a fighter farther. Crossing the arena boundary costs a life. The game also has built-in bots at fixed difficulty levels. They give us an expert to copy and opponents to measure progress against.

How far can an agent get by copying Chosen, the strongest bot? What does it gain by learning from its own games? \emph{Behavior cloning}, or imitation~\cite{nvidia}, trains a policy to predict an expert's recorded button presses. \emph{Reinforcement learning} lets the policy play and rewards it for what happens in its own games. We use Proximal Policy Optimization (PPO)~\cite{ppo}, which was also used to beat the world champions at the video game Dota~2~\cite{five}. In our main run, PPO starts from the imitation policy. In \emph{self-play}, the policy trains against an earlier version of itself instead of the bots.\footnote{Code and results are available at \href{https://github.com/Sagar-CK/brawlab}{\nolinkurl{github.com/Sagar-CK/brawlab}}.}

\begin{figure}[t]
\centering
\definecolor{ovblue}{HTML}{1F4E9C}
\definecolor{ovgray}{HTML}{6B7280}
\definecolor{ovorange}{HTML}{C2571A}
\begin{tikzpicture}[
  font=\footnotesize, >={Stealth[length=4.5pt]},
  flow/.style={->, line width=0.8pt, draw=black!65},
  stage/.style={draw=#1, fill=#1!7, rounded corners=3pt, line width=0.8pt,
    minimum width=1.568in, minimum height=0.86in, align=center, inner sep=3pt},
  panel/.style={font=\small, anchor=west, inner sep=0pt},
]
\node[panel] at (-0.79in,0.62in) {(a) Training: One network learns in three phases.};
\node[stage=ovgray]   (bc) at (0,0)      {\textbf{1. Imitation}\\[2pt] Copy the button presses\\ of Chosen, the strongest bot\\[2pt] \textcolor{black!60}{32,417 recorded games}};
\node[stage=ovblue]   (pp) at (1.96in,0) {\textbf{2. PPO}\\[2pt] Learn by playing against bots\\ (Medium up to Chosen)\\[2pt] \textcolor{black!60}{4,096 games}};
\node[stage=ovorange] (sp) at (3.92in,0) {\textbf{3. Self-play}\\[2pt] Play frozen earlier\\ versions of itself\\[2pt] \textcolor{black!60}{1,024 games}};
\draw[flow] (bc) -- (pp);
\draw[flow] (pp) -- (sp);
\node[below=3pt of bc] {\textbf{2}/300 wins vs.\ hardest bots};
\node[below=3pt of pp] {\textbf{290}/300 wins vs.\ hardest bots};
\node[below=3pt of sp] {\textbf{283}/300 wins vs.\ hardest bots};
\end{tikzpicture}\par
\medskip
\includegraphics[width=\linewidth]{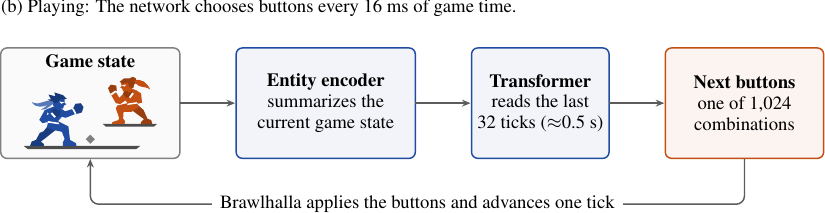}
\caption{One network first copies an expert, then learns from its own games. (a) The three training phases. The three hardest bots are Hard, Extreme and Chosen, and the network played the same 300 test games after each phase. (b) How the trained network plays. At each tick it reads the game state and chooses which buttons to press.}
\label{fig:overview}
\end{figure}
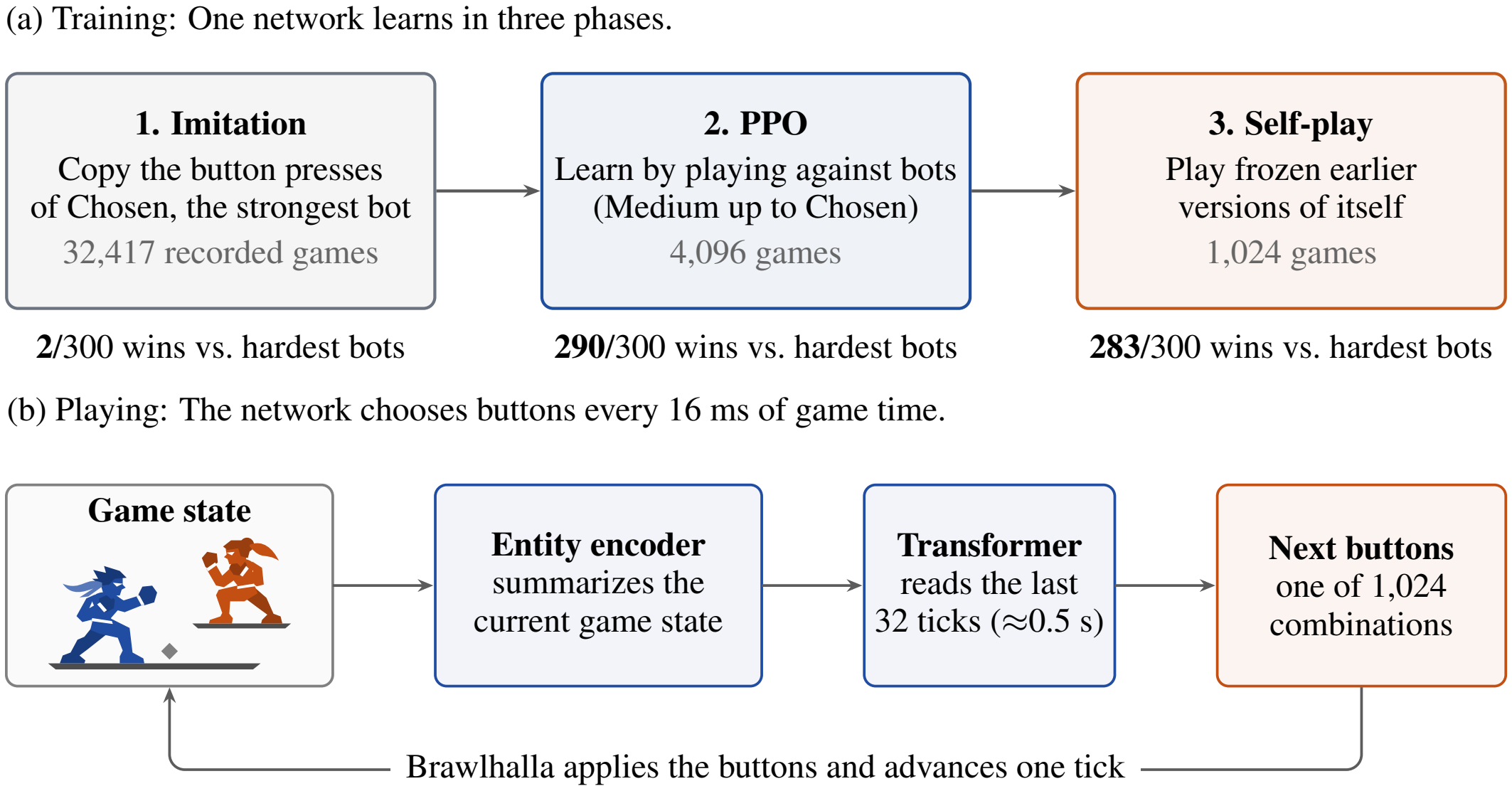

To our knowledge, this is the first demonstration of a learned Brawlhalla agent that reliably beats Chosen. Imitation alone won 2 of 300 games against the three hardest bots, and the same network won 290 after PPO. We built an offline environment that exposes the game state every 16 milliseconds of simulated time and waits for the policy to choose its buttons. We recorded 36,007 games played by Chosen, saving the game state and the buttons it pressed at each moment. Our pipeline (Figure~\ref{fig:overview}) trains one network by imitation on 32,417 of those games, then continues training with PPO and self-play.

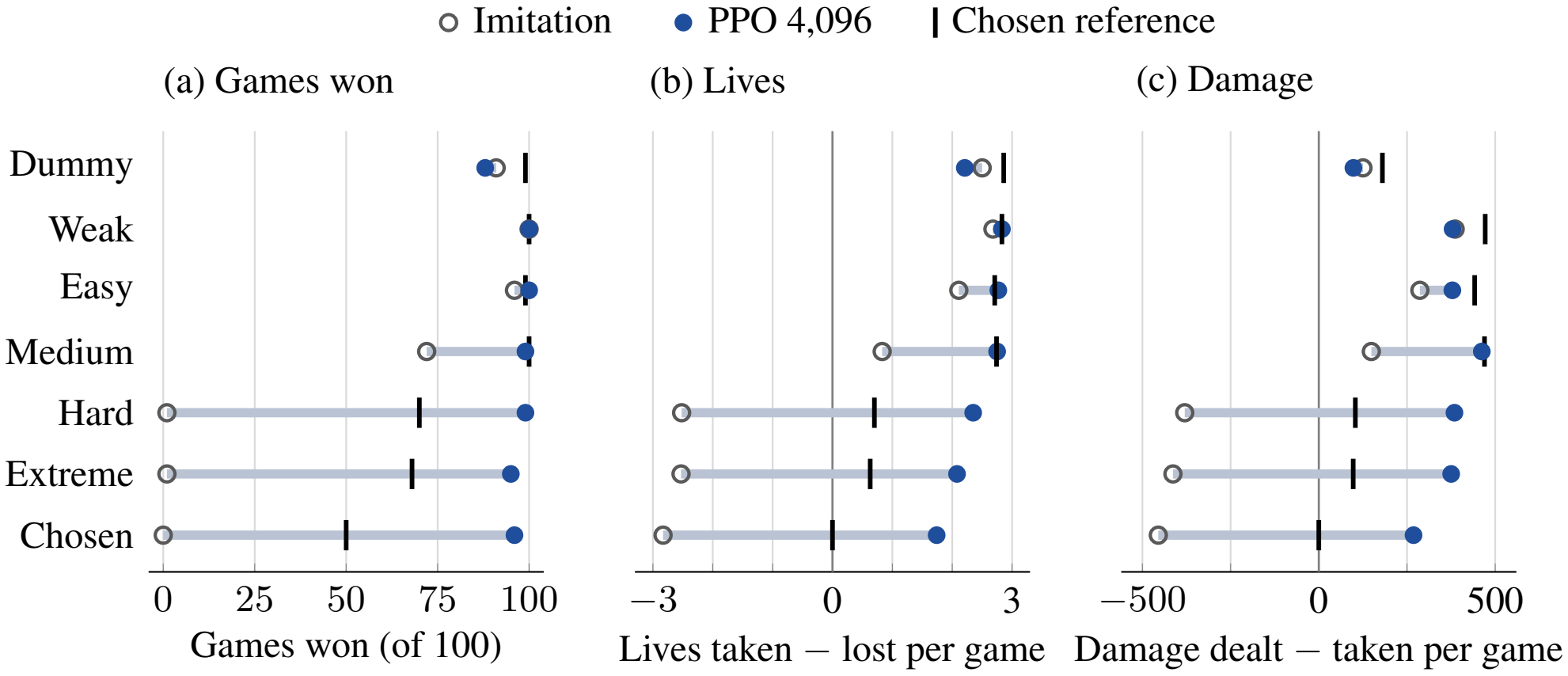
\begin{figure}[t]
\centering
\definecolor{ppoblue}{HTML}{1F4E9C}
\definecolor{linkgray}{HTML}{B9C3D3}
\begin{tikzpicture}
\begin{groupplot}[
  group style={group size=3 by 1, horizontal sep=0.3in, yticklabels at=edge left},
  scale only axis, width=1.3in, height=1.45in,
  ymin=0.4, ymax=7.6, ytick={1,...,7},
  yticklabels={Chosen,Extreme,Hard,Medium,Easy,Weak,Dummy},
  axis y line*=left, axis x line*=bottom, y axis line style={draw=none},
  major tick length=2pt, ytick style={draw=none},
  xmajorgrids, grid style={gray!30, line width=0.4pt},
  tick label style={font=\footnotesize}, label style={font=\footnotesize},
  xlabel style={yshift=2pt},
  title style={at={(0,1)}, anchor=south west, font=\small, yshift=-2pt},
  unbounded coords=jump,
  link/.style={linkgray, line width=2.2pt, forget plot},
  imi/.style={only marks, mark=o, mark size=1.9pt, mark options={draw=black!65, fill=white, line width=0.8pt}},
  ppo/.style={only marks, mark=*, mark size=1.9pt, mark options={draw=ppoblue, fill=ppoblue}},
  ref/.style={only marks, mark=|, mark size=3.6pt, mark options={draw=black, line width=1.1pt}},
]
\nextgroupplot[title={(a) Games won}, xlabel={Games won (of 100)},
  xmin=-4, xmax=104, xtick={0,25,50,75,100}]
\addplot[link] coordinates {(91,7)(88,7) (nan,nan) (100,6)(100,6) (nan,nan) (96,5)(100,5) (nan,nan)
  (72,4)(99,4) (nan,nan) (1,3)(99,3) (nan,nan) (1,2)(95,2) (nan,nan) (0,1)(96,1)};
\addplot[ref] coordinates {(99,7)(100,6)(99,5)(100,4)(70,3)(68,2)(50,1)};
\addplot[imi] coordinates {(91,7)(100,6)(96,5)(72,4)(1,3)(1,2)(0,1)};
\addplot[ppo] coordinates {(88,7)(100,6)(100,5)(99,4)(99,3)(95,2)(96,1)};
\nextgroupplot[title={(b) Lives}, xlabel={Lives taken $-$ lost per game},
  xmin=-3.3, xmax=3.3, xtick={-3,-2,...,3}, xticklabels={$-3$,,,0,,,3},
  legend style={at={(0.5,1.17)}, anchor=south, draw=none, font=\footnotesize,
    legend columns=3, /tikz/every even column/.append style={column sep=0.18in},
    /tikz/every odd column/.append style={column sep=2pt}}]
\draw[gray, line width=0.5pt] (axis cs:0,0.4) -- (axis cs:0,7.6);
\addplot[link] coordinates {(2.50,7)(2.21,7) (nan,nan) (2.68,6)(2.83,6) (nan,nan) (2.11,5)(2.77,5) (nan,nan)
  (0.83,4)(2.75,4) (nan,nan) (-2.52,3)(2.35,3) (nan,nan) (-2.53,2)(2.08,2) (nan,nan) (-2.83,1)(1.74,1)};
\addplot[imi] coordinates {(2.50,7)(2.68,6)(2.11,5)(0.83,4)(-2.52,3)(-2.53,2)(-2.83,1)};
\addplot[ppo] coordinates {(2.21,7)(2.83,6)(2.77,5)(2.75,4)(2.35,3)(2.08,2)(1.74,1)};
\addplot[ref] coordinates {(2.86,7)(2.83,6)(2.71,5)(2.74,4)(0.70,3)(0.63,2)(0.00,1)};
\legend{Imitation, PPO 4{,}096, Chosen reference}
\nextgroupplot[title={(c) Damage}, xlabel={Damage dealt $-$ taken per game},
  xmin=-560, xmax=560, xtick={-500,-250,0,250,500}, xticklabels={$-500$,,0,,500}]
\draw[gray, line width=0.5pt] (axis cs:0,0.4) -- (axis cs:0,7.6);
\addplot[link] coordinates {(125.2,7)(98.1,7) (nan,nan) (386.5,6)(379.2,6) (nan,nan) (286.5,5)(378.6,5) (nan,nan)
  (148.9,4)(462.1,4) (nan,nan) (-380.0,3)(384.5,3) (nan,nan) (-413.4,2)(375.2,2) (nan,nan) (-454.9,1)(268.5,1)};
\addplot[ref] coordinates {(180.3,7)(471.7,6)(441.8,5)(469.7,4)(103.6,3)(97.5,2)(0.0,1)};
\addplot[imi] coordinates {(125.2,7)(386.5,6)(286.5,5)(148.9,4)(-380.0,3)(-413.4,2)(-454.9,1)};
\addplot[ppo] coordinates {(98.1,7)(379.2,6)(378.6,5)(462.1,4)(384.5,3)(375.2,2)(268.5,1)};
\end{groupplot}
\end{tikzpicture}
\caption{Learning from its own games lets the agent beat the three hardest bots. Each row is one built-in bot, from easiest (top) to hardest (bottom). Imitation and PPO (after 4,096 training games) played the same 100 test games against each bot. Black ticks show the Chosen bot's results over 100 separate games against each bot. Higher is better in all three panels.}
\label{fig:ladder}
\end{figure}

To compare policies, we fixed 700 games covering 70 fighter characters, 13 stages and seven opponents (Figure~\ref{fig:ladder}). In self-play we ask whether beating an earlier version also improves play against other opponents.

\section{Related work}\label{sec:related}
\textbf{Imitation.} An early example of behavior cloning is a network that learned to drive a van by watching a human driver~\cite{alvinn}. Ross et al.\ show that a cloned policy's own mistakes take it to states the expert rarely visited, where its errors grow. They propose DAgger: the learner plays, and the expert labels the states the learner reaches~\cite{dagger}. Gu trained HAL on human replays of Super Smash Bros.\ Melee, conditioning its actions on the player and the desired return~\cite{hal}. Across character matchups, HAL won 97.4\% of games against the level-9 bot, 94.8\% against the imitation version of Phillip and 25\% against Phillip after self-play~\cite{hal,slippi}. Advantage-weighted regression gives more weight to examples followed by high return~\cite{awr}, the idea behind our success-weighted run.

\textbf{Reinforcement learning after imitation.} AlphaGo and AlphaStar start from human games and then improve with policy gradients and self-play~\cite{alphago,alphastar}. AlphaStar also penalizes departures from the imitation policy. Firoiu et al.\ train Melee agents with reinforcement learning and self-play~\cite{firoiu}. Slippi-AI trains Phillip by imitation of human play followed by self-play~\cite{slippi}. Faynt trained on about 840,000 human replays, then used PPO in games where both players controlled Fox~\cite{faynt}. Against one Slippi-AI checkpoint with no added delay on either side, Faynt's 10M policy won 23 of 68 games before PPO and all 68 afterward~\cite[Table~F.8]{faynt}. OpenAI Five used PPO~\cite{ppo} and self-play to beat the Dota~2 world champions~\cite{five}. We use PPO with generalized advantage estimation~\cite{gae}.

\textbf{Evaluation.} Henderson et al.\ show that reported results in deep reinforcement learning depend strongly on how they are evaluated~\cite{matters}. We therefore compare policies on the same fixed games and report confidence intervals for the main comparisons.

\textbf{Brawlhalla.} The strongest public results we found came from a Brawlhalla agent that plays from screen pixels in real time~\cite{scratch}. Its author reports taking 399 lives and losing 386 against Medium, compared with 66 taken and 409 lost against Hard. The author also tried PPO after imitation, but play got worse within an hour, which they blame on learning from a single real-time game. Our setting makes the task easier by giving the agent the game state directly and waiting for each decision.

\textbf{What is new here.} We apply established methods to Brawlhalla and, to our knowledge, train the first learned agent that reliably beats Chosen. We built an offline environment that waits for each decision and recorded 36,007 games. Gu combines the game state into one input per frame. Our network keeps fighters, items and platforms separate and uses attention to relate them. HAL, Slippi-AI and Faynt copy humans. Copying a built-in bot lets us test whether the copy can beat its own expert and measure where imitation falls short.

\section{Task, data and evaluation}
\textbf{Observations and actions.} The game advances in ticks of 16 ms. At each tick the policy reads the game state: the position, velocity, damage, lives, weapon and recent buttons of both fighters, the items on the stage and the stage layout. It also sees attacks in progress, how long until each fighter can dodge again, when the next weapon will appear and how much time is left. It answers with one of the $2^{10}=1{,}024$ combinations of the game's ten buttons.

\textbf{What makes the game hard.} The policy makes about 60 decisions per second of game time. Many of them only pay off later, since damage dealt now makes later hits send the opponent farther. One bad move near the edge can also cost a life.

\textbf{Opponents.} We use seven built-in opponents: Dummy, which essentially stands still, and the game's six difficulty levels, Weak, Easy, Medium, Hard, Extreme and Chosen.

\textbf{Demonstrations.} We recorded Chosen playing the bots from Weak through Chosen. We split the recorded games into 32,417 for training, 1,834 for validation and 1,756 for testing. The network learns to predict only Chosen's button presses, not those of the other bots.

\textbf{Games and scoring.} A \emph{setup} fixes the stage, the two characters, the opponent and the random seed of a game. We play every setup twice. The policy controls one fighter in the first game and the other fighter in the second (the two \emph{fighter slots}), so neither side gains from its character or starting position. A game ends when one fighter has lost three lives or after 480 seconds. The fighter that took more lives wins, and equal lives is a draw. A win earns one \emph{match point}, a draw half a point and a loss none. We also report net damage (damage dealt minus damage taken) and the lead in lives (lives taken minus lives lost). At each tick the policy gives every button combination a probability, then picks one at random using those probabilities.

\textbf{Evaluation games.} The \emph{test games} use 50 setups for each of the seven opponents, each played twice: $50\times7\times2=700$ games. We chose these setups before training began and used them only for testing. Their random seeds do not overlap with those used in recorded, training or development games. For the main run, we evaluated the imitation policy, PPO after 2,048, 3,072 and 4,096 games, and self-play after 256, 512 and 1,024 games once each on this set. The 70 \emph{development games} use five other setups per opponent to compare imitation variants and track training progress.
To see how strong the expert itself is, we also had the Chosen bot play 100 games against each opponent. These include the 70 development games but none of the test games. We call them the \emph{Chosen reference}. We drew 50 fresh setups for each direct match between policies and a separate 50 for each comparison against a common opponent, Chosen or PPO 4,096.

\textbf{Intervals.} We resample setups with replacement within each opponent level, keeping both fighter slots and all policies together. We report the 2.5th and 97.5th percentiles of 50,000 resamples as a 95\% confidence interval (CI). We trained each policy once, so these intervals measure variation across matchups for a fixed training run.

\section{Methods}
\textbf{Policy.} Figure~\ref{fig:overview}(b) shows the network. It first summarizes the game at each tick, then looks across the last 32 ticks, about half a second, to choose the next buttons. Let $o_t$ be the observation at tick $t$ and $h_t=(o_{t-31},\ldots,o_t)$ the last 32 ticks. An entity encoder turns each fighter, each object and the overall game state into a vector. Two self-attention layers then let these vectors share information, for example where a weapon is relative to a fighter. We concatenate the two fighter vectors and the global vector and linearly project them to $x_t$. A causal transformer, which sees only the current and past ticks, with eight layers, eight heads and width 256 reads $x_{t-31},\ldots,x_t$ and produces a feature $z_t=f_\theta(h_t)$. Four linear heads predict the next four button combinations:
\begin{equation}
\pi_{\theta,j}(a\mid h_t)=\operatorname{softmax}\!\big(W_j z_t+b_j\big)_a,\qquad j=1,\ldots,4,\quad a\in\{1,\ldots,1024\}.
\end{equation}
Each head gives a probability to all 1,024 combinations. Only the first head is used in play: the policy samples $a_{t+1}\sim\pi_{\theta,1}(\cdot\mid h_t)$, applies it and observes again. The other three are used only as extra targets during imitation. We write $\pi_\theta=\pi_{\theta,1}$. The final network has 10.5 million parameters. Across the 2,100 games in Figure~\ref{fig:latency}, the median of the per-game median CPU decision times was 8.4~ms.

\textbf{Imitation.} The network first learns to copy Chosen's recorded button presses. Let $a^*_{t+j}$ be the button combination Chosen held $j$ ticks after $t$ in the recordings $\mathcal D$. We minimize the cross-entropy of the four predictions, with most weight on the next tick:
\begin{equation}\label{eq:bc}
\mathcal L_{\mathrm{BC}}(\theta)=-\sum_{j=1}^{4} w_j\,\mathbb E_{(h_t,a^*)\sim\mathcal D}\big[\log\pi_{\theta,j}(a^*_{t+j}\mid h_t)\big],\qquad w=(0.4,\,0.2,\,0.2,\,0.2).
\end{equation}
The loss is low when the network gives high probability to the buttons Chosen pressed. Training ran for four hours on one H100 GPU: 54,573 updates with AdamW. We call the result the \emph{imitation policy} and write it $\pi_0$.

\textbf{PPO from the imitation policy.} PPO learns by trial and error: actions that turn out better than expected become more likely, and worse ones less likely. In each \emph{iteration}, the current policy plays eight new games. We then update the network using those games. The reward for choosing $a_{t+1}$ from $h_t$ is
\begin{equation}\label{eq:reward}
r_t=0.01\,(d^{+}_t-d^{-}_t)+(k^{+}_t-k^{-}_t)-s_t,
\end{equation}
where $d^{+}_t$ and $d^{-}_t$ are the damage dealt and taken, $k^{+}_t$ and $k^{-}_t$ the lives taken and lost, and $s_t=1$ when the policy loses a life with less than 50 damage on it. A fighter with so little damage is hard to knock out, so such a loss is usually a fall or a failed return to the stage. With these weights, 100 damage counts as much as one life, and a life lost at low damage counts twice. A value head $V_\phi$ on $z_t$ estimates the discounted return, the total future reward with later rewards counting less. With $\gamma=0.995$ and $\lambda=0.95$, the advantage of an action, how much better it was than expected, is~\cite{gae}
\begin{equation}\label{eq:gae}
\hat A_t=\sum_{k\ge0}(\gamma\lambda)^k\delta_{t+k},\qquad \delta_t=r_t+\gamma V_\phi(h_{t+1})-V_\phi(h_t).
\end{equation}
Let $\pi_{\mathrm{old}}$ be the policy that played these games, $\rho_t=\pi_\theta(a_{t+1}\mid h_t)/\pi_{\mathrm{old}}(a_{t+1}\mid h_t)$ how much more likely the new policy is to choose the same action, and $\tilde A_t$ the advantage standardized within the iteration. PPO's clipped objective~\cite{ppo} gives no further gain once $\rho_t$ moves more than $\epsilon$ from 1 in the direction the advantage favors. This discourages large changes in one iteration. We use the Kullback--Leibler divergence (KL) to penalize moving away from the imitation policy $\pi_0$~\cite{alphastar} and minimize
\begin{equation}\label{eq:ppo}
\mathcal L_{\mathrm{PPO}}(\theta)=\underbrace{-\mathbb E_t\big[\min(\rho_t\tilde A_t,\operatorname{clip}(\rho_t,1-\epsilon,1+\epsilon)\,\tilde A_t)\big]}_{\text{standard PPO}}+\underbrace{\beta\,\mathbb E_t\big[\mathrm{KL}\big(\pi_\theta(\cdot\mid h_t)\,\|\,\pi_0(\cdot\mid h_t)\big)\big]}_{\text{stay close to imitation}}.
\end{equation}
We set $\epsilon=0.2$ and $\beta=0.02$. We take at most 64 gradient steps per iteration, stopping early when the minibatch estimate of $\mathrm{KL}(\pi_{\mathrm{old}}\,\|\,\pi_\theta)$ exceeds 0.01:
\begin{equation}\label{eq:stop}
\hat{\mathbb E}_t\big[(\rho_t-1)-\log\rho_t\big]>0.01.
\end{equation}
Algorithm~\ref{alg:ppo} in Appendix~\ref{app:settings} gives the full loop. Each iteration uses one new setup against each of Medium, Hard, Extreme and Chosen, from both slots. We ran 512 iterations: 4,096 games, 49.0 million actions and 23,531 updates.

Two parts differ from standard PPO. We start from the imitation policy and penalize moving away from it, as in AlphaStar~\cite{alphastar}. We also add a penalty for losing a life at low damage, which is usually a fall off the stage.

\textbf{Self-play.} Starting from PPO 4,096, we continued training with the same optimizer, PPO settings and fixed imitation policy $\pi_0$. We ran four rounds of 32 iterations each, or 256 games per round. In each round the opponent was a frozen copy of the policy at the start of that round. We name the resulting checkpoints by their cumulative self-play games, 256, 512, 768 and 1,024. Self-play 768 served as the final round's opponent. Appendix~\ref{app:settings} gives the training settings.

\section{Results}
Three results stand out. Imitation was enough to beat the easier bots but won only 2 of 300 games against the three hardest. Longer training, a wider network and re-weighted examples did not fix this, but PPO did. Self-play then beat its own earlier versions, with no clear gain in points against the bots.

\begin{table}[t]
\caption{Match points on paired setups. The change is the later policy's score minus the earlier policy's score, with its 95\% CI. In the last three rows the two policies play each other.}
\label{tab:paired}
\centering\small\setlength{\tabcolsep}{5pt}
\begin{tabular}{@{}lrrr@{\ \ }l@{}}
\toprule
 & Earlier & Later & \multicolumn{2}{c}{Change [95\% CI]}\\
\midrule
\multicolumn{5}{@{}l}{\emph{700 test games}}\\
Imitation $\to$ PPO 4,096 & 368 & 682.5 & $+314.5$ & $[+303,\ +325.5]$\\
\quad of these, the 300 against Hard, Extreme and Chosen & 2.5 & 290 & $+287.5$ & $[+280.5,\ +293.5]$\\
PPO 2,048 $\to$ PPO 4,096 & 668 & 682.5 & $+14.5$ & $[+2.5,\ +26.5]$\\
PPO 3,072 $\to$ PPO 4,096 & 681 & 682.5 & $+1.5$ & $[-7.5,\ +10.5]$\\
PPO 4,096 $\to$ self-play 256 & 682.5 & 680.5 & $-2$ & $[-11.5,\ +7.5]$\\
Self-play 256 $\to$ self-play 512 & 680.5 & 684 & $+3.5$ & $[-5.5,\ +13]$\\
Self-play 512 $\to$ self-play 1,024 & 684 & 681 & $-3$ & $[-12.5,\ +6.5]$\\
\addlinespace
\multicolumn{5}{@{}l}{\emph{Direct matches of 100 games}}\\
PPO 4,096 against self-play 256 & 34 & 66 & $+32$ & $[+12,\ +50]$\\
Self-play 256 against self-play 512 & 39 & 61 & $+22$ & $[+4,\ +40]$\\
Self-play 512 against self-play 1,024 & 26.5 & 73.5 & $+47$ & $[+32,\ +61]$\\
\bottomrule
\end{tabular}
\end{table}

\subsection{Imitation alone}
\textbf{Test games.} The four-hour policy won 361 of 700 games, drew 14 and lost 325. It scored 100, 96.5 and 74 points against Weak, Easy and Medium, and 1, 1.5 and 0 against Hard, Extreme and Chosen.

\textbf{Network selection.} We compared nine imitation policies on the same 70 development games (Figure~\ref{fig:variants}). With pooling and 64 ticks of history, widths 256, 384 and 512 had similar validation losses after two hours (Figure~\ref{fig:loss}). After four hours, widths 256 and 512 won 174 and 173 of the same 350 games (25 setups per bot from both slots, including the 70 development games). We chose width 256 for its shorter median CPU decision time (6.3 versus 17.9~ms).

On the 70 development games, halving the history to 32 ticks made little difference (36 to 36.5 points). Replacing pooling with entity attention raised the score to 38.5. It also added 41 net damage per game (95\% CI $[12,\,70]$) with about the same number of parameters. Hiding loose weapons lowered the score to 34 (change $-4.5$, 95\% CI $[-7.5,\,-1]$). Hiding the opponent's buttons gave 36.5. We kept 32 ticks, entity attention and both inputs.

\textbf{Training time and weighting.} Training for six or eight hours instead of four lowered the validation loss slightly but brought no gain in play (38.5, 37 and 38 points). Weighting examples from 0.5 to 2 by damage, lives and game outcome over the next two seconds gave 37 points. We selected the four-hour policy, which scored 38.5 points to Chosen's 61. All nine policies lost all 30 games against Hard, Extreme and Chosen.

\textbf{Action prediction.} The four-hour policy's most probable action matched Chosen's on 91\% of 57,128 ticks from 128 validation games. Simply repeating the previous buttons would score 85.8\%, because Chosen rarely changes them. Button changes accounted for 14.2\% of ticks but 81.9\% of errors. On those 8,105 ticks the policy predicted a change 68\% of the time but matched the new combination only 48.3\% of the time. Accuracy on changes was 47.9\% at six hours and 48.6\% at eight.

\textbf{States reached in play.} We grouped states by position, vertical speed, distance to the opponent and air jump use (Figure~\ref{fig:coverage}). Rare states are those Chosen almost never visits: the least common 5\% of its time, plus any it never reached in the training sample. In 524 test games the policy spent 10.5\% of its active time in rare states, against 5.3\% in matched Chosen recordings (difference 5.3 percentage points, 95\% CI $[5.0,\,5.5]$). It lost a life within two seconds of 11.4\% of rare states and 1.9\% of other states. Chosen showed the same pattern (3.3\% versus 0.7\%).

\textbf{DAgger.} In our earlier DAgger pilot~\cite{dagger}, Chosen labeled the learner's states in 160 games. We trained two policies for 500 updates each, one on expert games alone and one with these labels added. Adding the labels improved agreement with Chosen on sampled ticks from 22 held-out games (60.0\% to 62.2\%) but did not improve play. The DAgger policy won 1 of 90 games against the three hardest bots and the control won 6. Chosen may itself struggle to recover from positions it rarely reaches in its own games.

\subsection{PPO against the bots}\label{sec:ppo}
\textbf{Test games.} PPO 4,096 won 677 of the 700 games, drew 11 and lost 12 (Figures~\ref{fig:scores}--\ref{fig:stages}). Of the 314.5 match points it gained over imitation, 287.5 came against Hard, Extreme and Chosen (Table~\ref{tab:paired}). Against these bots it scored 99, 95 and 96 points out of 100. The Chosen reference scored 70, 68 and 50 on its own games. Across all seven opponents, mean damage dealt per game rose from 297 to 454, and damage taken fell from 340 to 119.

On the 524 games in Figure~\ref{fig:coverage}, PPO 4,096 spent 7.1\% of its active time in rare states, down from 10.5\% for imitation. The share of rare observations followed by a lost life within two seconds fell from 11.4\% to 6.1\%.

\begin{figure}[t]
\centering
\includegraphics{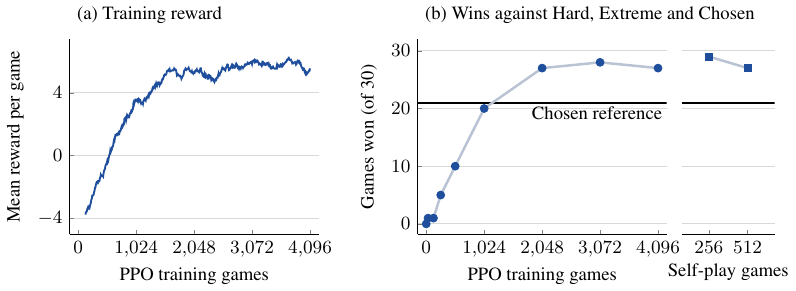}
\caption{PPO training from the imitation policy. (a) Mean reward over the last 128 training games. (b) Games won against Hard, Extreme and Chosen at the checkpoints shown, on the 30 such games among the 70 development games. The line marks the Chosen reference on the same 30 games. Squares follow one and two rounds of self-play from PPO 4,096.}
\label{fig:progress}
\end{figure}

\textbf{How did imitation help?} We ran PPO twice more on the same training setups without the imitation penalty ($\beta=0$), once from the imitation policy and once from scratch (random weights). After 4,096 training games, PPO won 666 of 700 test games starting from imitation and 12 from scratch. Against the three hardest bots, wins fell from 290 to 279 out of 300 when we removed the penalty and to zero when we also skipped imitation. After 8,192 training games, PPO from scratch won 15 of 700, including 1 of 300 against the three hardest bots. In these runs, even doubling the number of PPO games did not make up for skipping imitation.

\textbf{Learning curve.} Damage improved before wins did (Figures~\ref{fig:progress}, \ref{fig:training} and~\ref{fig:checkpoints}). After 128 training games, the policy dealt 44 more net damage per development game than imitation (95\% CI $[14,\,75]$), while its score rose by 2 points (CI $[0,\,5]$). Mean reward over the last 128 training games crossed zero near game 550 and reached $+5.25$ by game 2,048.

After 2,048, 3,072 and 4,096 training games, the policy won 27, 28 and 27 of 30 development games against the three hardest bots. On the 700 test games the second 2,048 training games added 14.5 match points (CI $[2.5,\,26.5]$), 10 against Chosen.

On 50 new setups against Chosen (Figure~\ref{fig:fresh}), PPO 4,096 won 89 games. PPO 2,048 won 84 and drew two. Their scores were 89 and 85 (change $+4$, CI $[-6,\,14]$). PPO 4,096 took 83 less damage per game (CI $[55,\,112]$) and finished 40 seconds sooner (CI $[29,\,52]$).

\subsection{Self-play}
Self-play 256 won 66 of 100 games against PPO 4,096 (95\% CI $[56,\,75]$). Self-play 512 then won 61 of 100 against self-play 256 (CI $[52,\,70]$, Figure~\ref{fig:selfplay}). Against the bots, their mean leads grew by 0.07 and 0.09 lives per game over PPO 4,096 (Table~\ref{tab:six}).

Would two more rounds widen that lead? Self-play 1,024 won 72 games against self-play 512, drew 3 and lost 25, earning 73.5 of 100 points (CI $[66,\,80.5]$). Yet against the bots its lead fell from 2.48 to 2.43 lives per game (change $-0.057$, 95\% CI $[-0.121,\,0.009]$). Its score fell from 684 to 681 points (CI for the change $[-12.5,\,6.5]$).

We also played both checkpoints against PPO 4,096 on the same 50 new setups. Self-play 512 scored 82 points and self-play 1,024 scored 83.5 (change $+1.5$, CI $[-8,\,11]$). Net damage rose against PPO but fell against the bots (Table~\ref{tab:transfer}). The later policy beat the earlier one directly, but we found no clear gain in points against common opponents.
\begin{table}[H]
\centering\small
\caption{Doubling self-play from 512 to 1,024 games. Both checkpoints faced the same opponents on the same setups. Changes are later minus earlier, with paired 95\% CIs.}
\label{tab:transfer}
\begin{tabular}{@{}llrrr@{\ \ }l@{}}
\toprule
Opponent & Measure & 512 & 1,024 & \multicolumn{2}{c}{Change [95\% CI]}\\
\midrule
PPO 4,096 & Points out of 100 & 82 & 83.5 & $+1.5$ & $[-8,\ +11]$\\
 & Net damage per game & 163 & 231 & $+68$ & $[+33,\ +103]$\\
 & Lead in lives per game & 1.15 & 1.32 & $+0.17$ & $[-0.13,\ +0.47]$\\
\addlinespace
Seven bots & Points out of 700 & 684 & 681 & $-3$ & $[-12.5,\ +6.5]$\\
 & Net damage per game & 356 & 343 & $-13$ & $[-24,\ -2]$\\
 & Lead in lives per game & 2.483 & 2.426 & $-0.057$ & $[-0.121,\ +0.009]$\\
 & Wins by three lives & 448 & 440 & $-8$ & $[-31,\ +15]$\\
\bottomrule
\end{tabular}
\end{table}

\subsection{How play changed, and where it falls short}
PPO narrowed the policy's attacks. Four attack types made up 85\% of PPO 4,096's attacks in the test games, against 54\% for imitation and 42\% for the Chosen reference (Figure~\ref{fig:attacks}). On the development games it picked up a weapon on 58\% of its visits to one, against 44\% for imitation (Figure~\ref{fig:play}).

The games also show two weaknesses. First, Dummy. PPO 4,096 drew 11 of its 100 test games against it, all at the time limit. Dummy sometimes starts a life on a high platform and stays there. PPO took 11 of 41 such lives, and the Chosen reference 47 of 51. Self-play 256 and 512 still drew 13 and 8 games against Dummy. Second, PPO 4,096 lost 103 lives at low damage in the test games, against 63 for PPO 2,048, although it lost fewer lives overall (342 against 399).

\section{Limitations and future work}
\textbf{Unfamiliar opponents.} PPO 4,096 scored lowest against Dummy, a bot it never trained on. PPO trained against four of the seven bots, Medium through Chosen. All 11 of PPO 4,096's draws were against Dummy, which sometimes stays on a high platform. Low-damage losses rose from 63 to 103 between PPO 2,048 and PPO 4,096, and 26 of those 40 extra losses were against Dummy, Weak and Easy. The policy likely became more specialized to its training opponents. Adding the easier bots to training would test this.

\textbf{Recovering from mistakes.} Gu's earlier imitation policy could recover from unusual inputs~\cite{hal}. Human replays may show more ways to recover than a single bot's games. We could train separate policies on human and Chosen games and compare them from the same offstage positions.

\textbf{Real-time play.} The offline game waits for each decision and exposes its state directly. In a live game, the agent would have to read the screen, and the game would move on while it decides. We expect it to play worse there, since it never trained with delay or missing information. Training with a delay of a few ticks would be a first step. Playing humans in real time from screen images would require a different evaluation.

\textbf{Training budgets.} We ran each PPO condition once. Without the imitation penalty, PPO took 48.0 million actions in 4,096 games when it started from imitation and 14.3 million when it started from scratch. The policy trained from scratch played shorter games, so even after 8,192 games it had taken only 37.7 million actions.

\textbf{Self-play.} Each self-play round trains against one frozen opponent. A policy can learn to exploit that opponent's habits without improving against others. We could train against a mix of bots and earlier checkpoints, as in AlphaStar's league~\cite{alphastar}. To test whether gains against the latest opponent come at the cost of earlier wins, we would play a round-robin among saved checkpoints and test each against all seven bots on the same new setups.

\section{Conclusions}
We asked how far an agent can get by copying an expert, and what it gains by learning from its own games. Copying Chosen was enough to beat the easier bots, but it won only 2 of 300 games against the three hardest. After 4,096 games of PPO, the same network won 290 of those 300 games, and it beat Chosen, the bot it had copied, in 96 of 100. To our knowledge, this is the first learned Brawlhalla agent to reliably beat Chosen. It rests on an offline environment, a new set of recorded games and a network that relates fighters, items and platforms through attention.

We also looked at why imitation fell short. Longer training and a wider network did not help. The imitation policy was in rare situations twice as often as Chosen, and lost more lives there.

Two lessons stand out. First, predicting an expert well is not the same as playing well. The imitation policy predicted 91\% of Chosen's button presses correctly, but only 48\% when Chosen changed buttons. Second, beating an earlier version of a policy does not prove that it has improved overall. Our final self-play policy won 72 of 100 games against its version from halfway through, with no clear gain against the bots.

\clearpage
\appendix
\raggedbottom
\section{Imitation}\label{app:imitation}
\begin{figure}[H]
\centering
\includegraphics{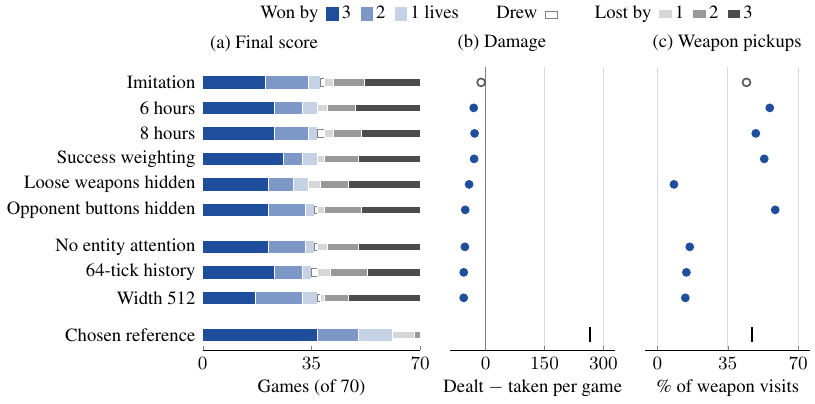}
\caption{Nine imitation variants on the 70 development games. Imitation is the four-hour policy PPO started from. The next five rows train it longer, weight successful demonstrations, or hide an input. The following three remove entity attention, then lengthen the history from 32 to 64 ticks, then widen the network from 256 to 512. A bar splits the 70 games by the difference in lives at the end, with games won drawn taller. None of the variants won a game against Hard, Extreme or Chosen. The last row is the Chosen reference on the same 70 games.}
\label{fig:variants}
\end{figure}

\begin{figure}[H]
\centering
\includegraphics{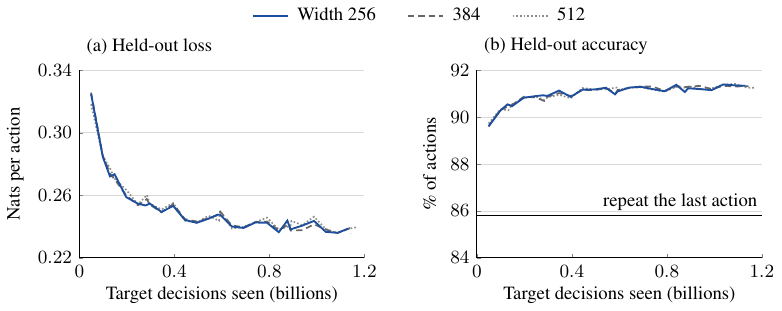}
\caption{Imitation learning curves for network widths 256, 384 and 512, each trained for two hours with 64 ticks of history. Here and in Section~5.1, we selected 128 validation games by sorting the hashes of their filenames. We sampled windows a quarter and three quarters of the way through each game, scoring 57,128 actions across all Chosen perspectives. The final losses are 0.239, 0.236 and 0.240 nats. The line in (b) is the accuracy of repeating the last action.}
\label{fig:loss}
\end{figure}

\begin{figure}[H]
\centering
\includegraphics{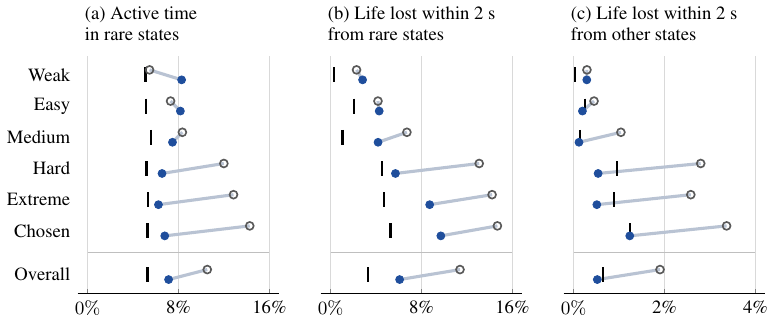}
\caption{Every 256 ms while both fighters were active, we recorded screen position, vertical speed, horizontal distance to the opponent and whether the fighter had used an air jump. We matched by stage, opponent and fighter slot, requiring at least 10 expert training games and two held-out games for each slot. This excluded all 50 Dummy setups and 38 others, leaving 262 setups (524 games). We used up to 40 training games per group, 5,440 in all, to identify rare states. Open circles show imitation and blue dots show PPO 4,096 on the same 524 games. Black ticks show 1,724 held-out Chosen games weighted to match by stage, opponent and fighter slot. (a) Share of active time in rare states. (b, c) Share of observations followed by a lost life within two seconds, with a smaller scale in (c). We resampled setups within stage and opponent, keeping both slots and policies together, and independently resampled Chosen games within each group. From imitation to PPO, (a) fell by 3.4 percentage points (95\% CI $[3.0,\,3.8]$) and (b) by 5.3 points ($[4.4,\,6.2]$).}
\label{fig:coverage}
\end{figure}

\section{The 700 test games}\label{app:bank}
\begin{table}[H]
\caption{The seven policies on the 700 test games. The first eight rows are match points, of 100 per bot and of 700 in all. Net damage is the damage dealt minus the damage taken, and the lead in lives is the lives taken minus the lives lost.}
\label{tab:six}
\centering\small\setlength{\tabcolsep}{4.5pt}
\newcommand{\h}{\phantom{.5}}
\begin{tabular}{@{}lrrrrrrr@{}}
\toprule
 & & \multicolumn{3}{c}{PPO} & \multicolumn{3}{c}{Self-play}\\
\cmidrule(lr){3-5}\cmidrule(l){6-8}
 & Imitation & 2,048 & 3,072 & 4,096 & 256 & 512 & 1,024\\
\midrule
Dummy & 95\h & 95.5 & 94.5 & 93.5 & 93.5 & 96\h & 97\h\\
Weak & 100\h & 100\h & 100\h & 100\h & 100\h & 100\h & 100\h\\
Easy & 96.5 & 100\h & 100\h & 100\h & 99\h & 100\h & 100\h\\
Medium & 74\h & 97\h & 100\h & 99\h & 100\h & 100\h & 100\h\\
Hard & 1\h & 93\h & 98\h & 99\h & 99\h & 97.5 & 98\h\\
Extreme & 1.5 & 96.5 & 96.5 & 95\h & 93.5 & 97\h & 95\h\\
Chosen & 0\h & 86\h & 92\h & 96\h & 95.5 & 93.5 & 91\h\\
All seven bots & 368\h & 668\h & 681\h & 682.5 & 680.5 & 684\h & 681\h\\
\addlinespace
Games won & 361\h & 663\h & 675\h & 677\h & 673\h & 679\h & 677\h\\
Games drawn & 14\h & 10\h & 12\h & 11\h & 15\h & 10\h & 8\h\\
Games lost & 325\h & 27\h & 13\h & 12\h & 12\h & 11\h & 15\h\\
\addlinespace
Net damage per game & $-43$\h & $+340$\h & $+338$\h & $+335$\h & $+360$\h & $+356$\h & $+343$\h\\
Lead in lives per game & $+0.03$ & $+2.28$ & $+2.40$ & $+2.39$ & $+2.46$ & $+2.48$ & $+2.43$\\
\bottomrule
\end{tabular}
\end{table}

\begin{figure}[H]
\centering
\includegraphics{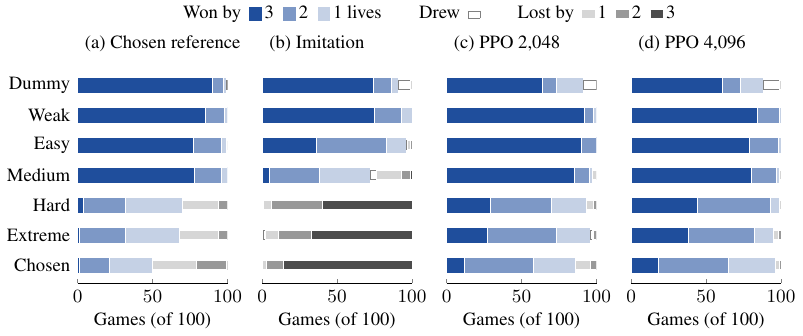}
\caption{Final scores against each bot. A bar splits 100 games by the difference in lives at the end. (a) The Chosen reference, on its own 100 games per bot. (b--d) Imitation, PPO 2,048 and PPO 4,096 on the same 100 test games per bot. Of their 700 test games, they won 194, 422 and 426 without losing a life, and 112, 125 and 90 games ended within one life. Table~\ref{tab:six} lists all seven policies.}
\label{fig:scores}
\end{figure}

\begin{figure}[H]
\centering
\includegraphics{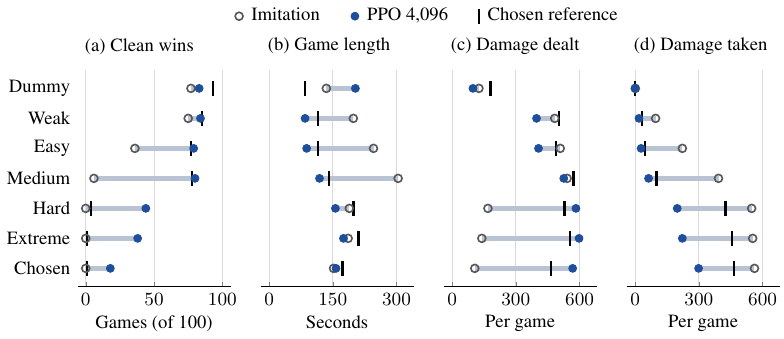}
\caption{The test games of Figure~\ref{fig:scores} for imitation and PPO 4,096, with the Chosen reference as ticks. A clean win is a game won without losing a life.}
\label{fig:measures}
\end{figure}

\begin{figure}[H]
\centering
\includegraphics{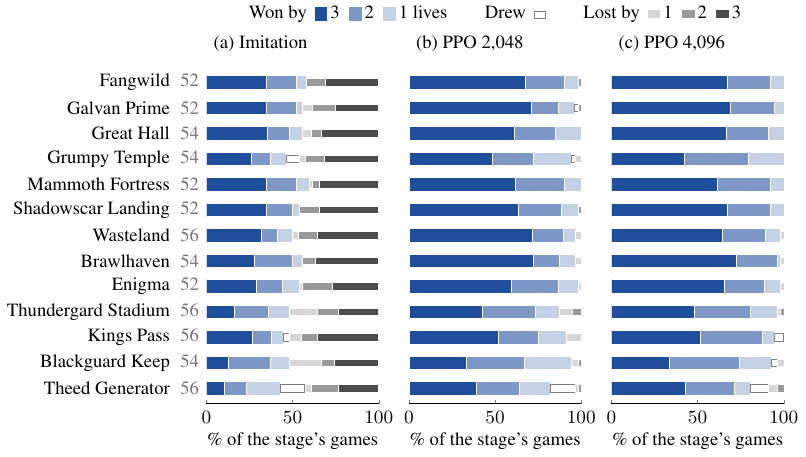}
\caption{The test games of Figure~\ref{fig:scores} by stage, with the number of games per policy beside each name. All eleven draws of PPO 4,096 are time-limit games against Dummy.}
\label{fig:stages}
\end{figure}

\begin{figure}[H]
\centering
\includegraphics{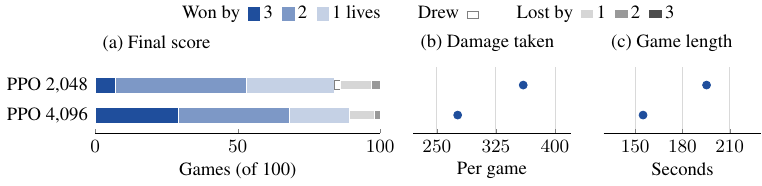}
\caption{PPO 2,048 and PPO 4,096 against Chosen on the same 100 further games, 50 setups played from both fighter slots.}
\label{fig:fresh}
\end{figure}

\section{Training games, checkpoints and self-play}\label{app:checkpoints}
\begin{figure}[H]
\centering
\includegraphics{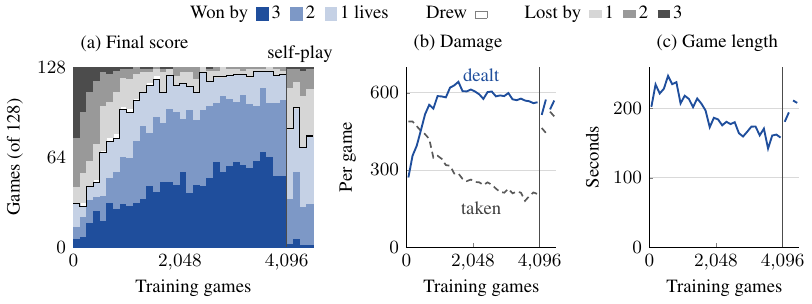}
\caption{The first 4,608 training games in groups of 128, covering PPO against the bots and the first two rounds of self-play. In (a) the black line is the number of games won. From the first 2,048 games against the bots to the second, the share of games won rose from 66\% to 94\%, damage taken per game fell from 362 to 222, and the mean game shortened from 214 to 168 seconds.}
\label{fig:training}
\end{figure}

\begin{figure}[H]
\centering
\includegraphics{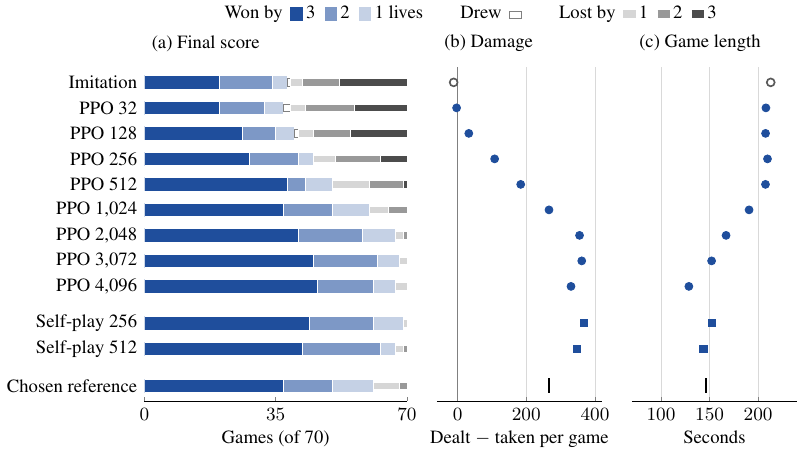}
\caption{Checkpoints evaluated on the same 70 development games, ten per bot. PPO rows count training games against the bots, self-play rows the further games of self-play. The last row is the Chosen reference on the same 70 games.}
\label{fig:checkpoints}
\end{figure}

\begin{figure}[H]
\centering
\includegraphics{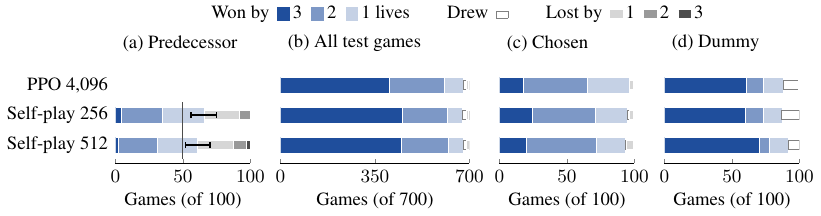}
\caption{The first two rounds of self-play from PPO 4,096. (a) Each against the policy it trained against, on its own 50 new setups played from both fighter slots: 66 and 61 wins of 100. Error bars are 95\% CIs, and the line marks an even match. (b) The 700 test games: 677, 673 and 679 wins, of which 404, 450 and 448 by three lives. (c,~d) The 100 test games against Chosen and the 100 against Dummy.}
\label{fig:selfplay}
\end{figure}

\section{How the policies played}\label{app:play}
\begin{figure}[H]
\centering
\includegraphics{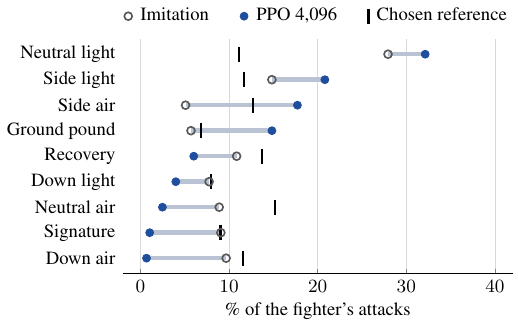}
\caption{Each attack type's share of a fighter's attacks, on the games of Figure~\ref{fig:measures}. Light and air attacks come in neutral, side and down directions; signature, recovery and ground pound are heavy attacks. Four types made up 85\% of PPO's attacks, 54\% of imitation's and 42\% of the Chosen reference's.}
\label{fig:attacks}
\end{figure}

\begin{figure}[H]
\centering
\includegraphics{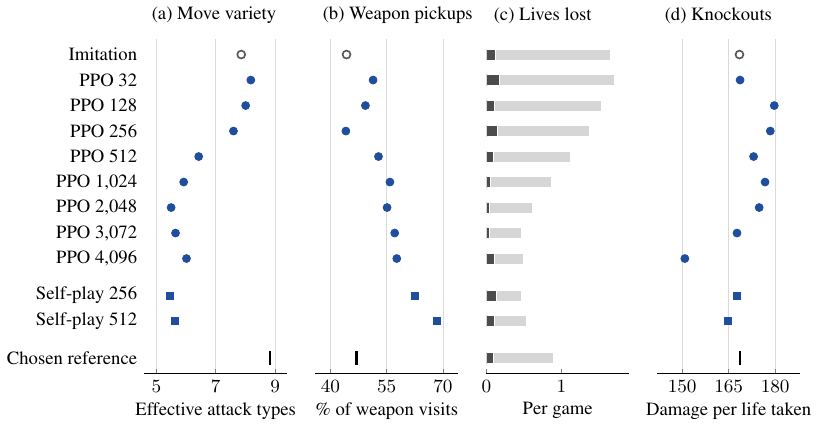}
\caption{How each checkpoint fought, on the games of Figure~\ref{fig:checkpoints}. (a) Effective number of attack types: two types used equally often give 2. (b) Visits to a loose weapon that ended in a pickup. (c) Lives lost per game, the dark part with under 50 damage. (d) Damage dealt per life taken.}
\label{fig:play}
\end{figure}

\begin{figure}[H]
\centering
\includegraphics{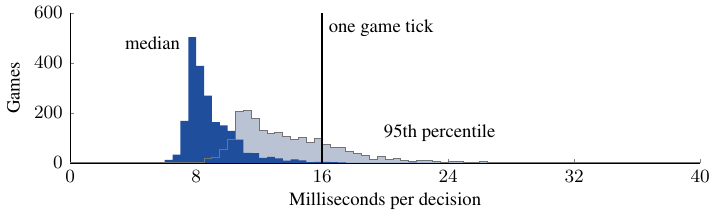}
\caption{CPU decision times for the 32-tick network with entity attention. We measured the median and 95th percentile in each of 700 test games for each of three policies (imitation, PPO 2,048 and PPO 4,096). The median exceeded one game tick (16~ms) in 10 games and the 95th percentile in 466. The game waits for each decision. Machine load and the number of games running at once varied.}
\label{fig:latency}
\end{figure}

\section{Training settings}\label{app:settings}
\begin{algorithm}[H]
\caption{PPO from an imitation policy, against opponents $\mathcal O$}\label{alg:ppo}
\begin{algorithmic}[1]
\State $\theta\gets\theta_0$, the four-hour imitation weights. $\pi_0=\pi_{\theta_0}$ stays fixed.
\For{each iteration}
\State Play 8 new games with $\pi_\theta$ against $\mathcal O$: 4 new setups, each from both slots
\State Store $h_t$, $a_{t+1}$, $\log\pi_{\mathrm{old}}(a_{t+1}\mid h_t)$ and $r_t$ (Eq.~\ref{eq:reward}) for every tick
\State Fit $V_\phi$ to the iteration's $\lambda$-returns. Compute $\hat A_t$ (Eq.~\ref{eq:gae}) and standardize it within the iteration
\For{up to 2 passes over minibatches of 32 windows of 128 consecutive actions}
\State Stop the iteration if the KL estimate of Eq.~\ref{eq:stop} exceeds 0.01, or after 64 updates
\State Update $\theta$ on $\mathcal L_{\mathrm{PPO}}$ (Eq.~\ref{eq:ppo}) with AdamW, learning rate $10^{-5}$
\EndFor
\EndFor
\end{algorithmic}
\end{algorithm}

\begin{table}[H]
\caption{Settings for the imitation policy, PPO and self-play.}
\label{tab:settings}
\centering\small
\begin{tabularx}{\linewidth}{@{}lY@{}}
\toprule
Policy & Width 256, 8 transformer layers, 8 heads, rotary positions, 32-tick history. Entity encoder with 2 attention layers. 4 action heads over 1,024 button combinations. 10.5 million parameters.\\
\addlinespace
Imitation & 32,417 recorded games. AdamW, $\beta=(0.9,0.95)$, learning rate $3\times10^{-4}$ after 100 warmup steps, weight decay 0.1. 128 sequences of 256 ticks per update. 54,573 updates in 3 h 55 min on one H100 GPU, covering 1.35 billion target decisions with repeats. Seed 101.\\
\addlinespace
PPO against bots & 512 iterations of 8 games: Medium, Hard, Extreme and Chosen on one new setup each, from both slots. $\gamma=0.995$, $\lambda=0.95$, $\epsilon=0.2$, $\beta=0.02$. AdamW, learning rate $10^{-5}$, no weight decay, gradient norm clipped to 1. At most 2 passes and 64 updates per iteration. Value head with one hidden layer of 256 units, fitted for 64 steps of 512 samples per iteration at learning rate $3\times10^{-4}$. 27,441,168 actions and 13,009 updates through 2,048 games; 48,998,746 actions and 23,531 updates through 4,096. The first 2,048 games took about 29 hours on eight CPU game instances, with a GPU update after each iteration.\\
\addlinespace
Self-play & Four rounds of 32 iterations of 8 games (1,024 total). Each iteration uses 4 new setups, each from both slots, against the policy as it was at the start of the round. PPO settings and $\pi_0$ as above.\\
\addlinespace
Play & One action sampled per 16 ms tick at temperature 1. Three lives, 480 s limit, a draw scores half a point.\\
\bottomrule
\end{tabularx}
\end{table}

\end{document}